\documentclass{article}

\usepackage[final,dblblindworkshop]{neurips_2026}

\workshoptitle{Dynamic Alignment on Human-AI Coupled System (BiAlign Workshop)}

\usepackage[utf8]{inputenc}
\usepackage[T1]{fontenc}
\usepackage{hyperref}
\usepackage{url}
\usepackage{booktabs}
\usepackage{amsfonts}
\usepackage{amsmath}
\usepackage{microtype}
\usepackage{xcolor}
\usepackage{graphicx}
\usepackage{float}
\hypersetup{hidelinks}

\title{Learning From Its Own Critique: Dynamic Rich-Feedback Alignment in Multi-Turn Dialog}

\author{
  \textbf{Siddharth Sabata \quad Sanjana Ravi \quad Bogdan Salyp \quad Callum Ward} \\
  \textbf{Miguel Neves Fonseca \quad William Baker \quad Mohd Sadiq \quad Rajath Rao \quad Vincent Wilmet} \\
  \textbf{Prasad Vellanki \quad Amit Manjhi \quad Jofish Kaye} \\
  Inflection AI
}

\begin{document}

\maketitle

\begin{abstract}
Human--AI coupled systems are hard to study directly: interventions require
care with real users, whose internal states are only indirectly observable.
We study a controlled proxy using a persona-conditioned user simulator whose
emotional state evolves over the conversation. We test whether its textual
critiques improve or destabilize policy learning. In
\textsc{RLVER-EN}, an English adaptation of a multi-turn emotional-support
environment, we compare scalar-reward learning (GRPO) with failure-routed
self-distillation across four Qwen3 scales (8B--32B). In this single-seed
study, critique-based self-distillation harms the 8B policy (mean gap $-2.4$
points) but helps at 32B ($+1.8$), where it also speeds learning. An offline
critique screen matches the ordering of best-checkpoint gains across all
four tiers. These results suggest that richer feedback alone is insufficient
for dynamic alignment: its benefit depends on the learner's ability to use
it as the interaction evolves. Whether this pattern generalizes across
training runs and transfers to real human--AI interactions remains open.
\end{abstract}

\begin{figure}[H]
  \centering
  \includegraphics[width=0.80\linewidth]{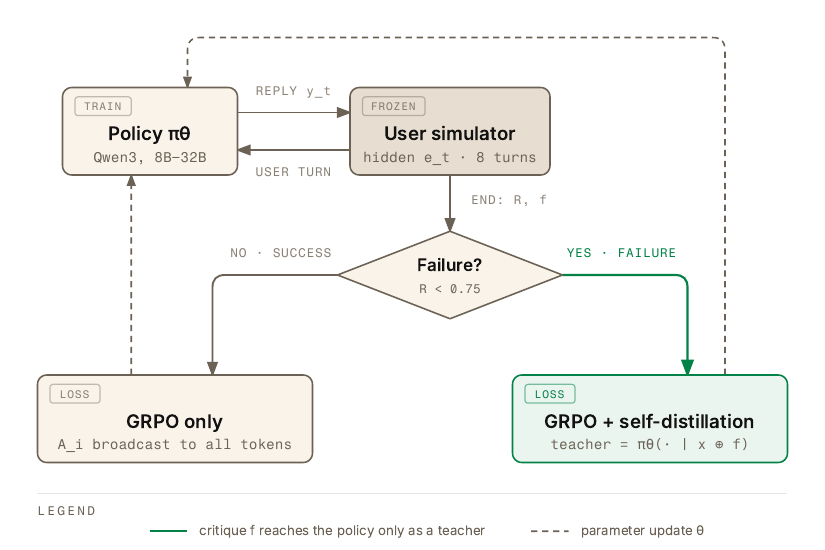}
  \caption{Training in \textsc{RLVER-EN}. A frozen simulator updates hidden
  emotion and supplies terminal reward $R$ and critique $f$. Successes receive
  GRPO only; eligible failures additionally distill from the same policy
  conditioned on $f$ (Eq.~\ref{eq:hybrid}). The acting policy sees only dialog.}
  \label{fig:method}
\end{figure}

\clearpage
\section{Introduction}

Reinforcement learning for interactive agents compresses an episode to a
terminal scalar, which gives limited credit assignment for individual
replies in multi-turn dialog. Each response changes the user's state,
shaping later turns and feedback. Policy updates then affect subsequent
interactions. Alignment is therefore a property of the evolving human--AI
system \citep{shen2024bidirectional}.

Textual critique can explain a failure rather than merely score it, but is not
automatically useful. Optimizing imperfect or gameable feedback can reward
sycophancy, manipulation, or proxy exploitation
\citep{casper2023rlhf,sharma2023sycophancy,williams2024manipulation}; and a
self-teacher helps only if it can produce a better reply from the critique.
Otherwise distillation amplifies a poor teacher. We therefore ask:
\emph{when does a model become capable enough to learn from its own critique
in conversational alignment?}

We test this hypothesis in \textsc{RLVER-EN}, where a persona-conditioned LLM
user simulator carries hidden emotion across multiple turns and produces both
a terminal reward and textual analyses of the trajectory
\citep{wang2025rlver}. We compare Group Relative Policy Optimization (GRPO;
\citealp{shao2024deepseekmath}) with failure-routed Self-Distillation Policy
Optimization (SDPO; \citealp{huebotter2026sdpo}), routed in the style of
Sample-Routed Policy Optimization (SRPO; \citealp{li2026srpo}), at four Qwen3
scales: 8B, 14B, 30B-A3B (MoE, about 3B active), and 32B.

\paragraph{Contributions.}
We bring critique-based self-distillation into multi-turn RL against an
evolving simulated user, introduce the \textsc{RLVER-EN} English adaptation,
and observe a task-dependent capability floor: the intervention harms 8B
and improves learning at 32B in this grid. An offline critique screen
matches the four-tier ordering of best-checkpoint gains.

\section{Background}

\paragraph{Dynamic alignment and emotional support.}
Prior work introduced human-authored support
conversations and LLM-based augmentation
\citep{liu2021esconv,zheng2022augesc}, and segment-level preference optimization
for consequential spans in multi-turn social interaction
\citep{kong2025segmentsdpo}. RLVER's SAGE-based score correlates with
utterance-level empathy and established relationship measures
\citep{zhang2025sage}. This controlled loop remains a simulated proxy, not
evidence of human benefit.

\paragraph{From scalar RL to rich feedback.}
GRPO optimizes scalar outcomes using group-relative advantages
\citep{shao2024deepseekmath}.
SDPO conditions the current policy on textual feedback and distills that
distribution into the unconditioned policy, providing token-level supervision
without an external teacher \citep{huebotter2026sdpo}. SRPO addresses noisy distillation on correct samples
by routing failures to SDPO and successes to GRPO \citep{li2026srpo}; we adopt
this principle. RAPO combines scalar and reaction-derived verbal
feedback for emotional support with an EMA teacher \citep{ye2026rapo}. We
instead hold the simulator, reward, and training configuration fixed and vary policy scale and
architecture.

\section{Methods}

\paragraph{Environment, reward, and English adaptation.} Figure~\ref{fig:method}
summarizes one training step. A simulated user begins from a persona and hidden back-story with emotion
$e_0=30$ on a 0--100 scale. After policy turn $t$, a frozen simulator first
produces an emotion analysis and signed change $\Delta_t$, updating the hidden
state to $e_t$; a second call generates the next user utterance conditioned on
the resulting emotion band. The analysis explains which aspects of the reply
helped or harmed the user and why, rather than merely exposing the scalar
change. The policy sees only the dialog. An episode ends after eight policy
turns, when the user says goodbye, when $e_t=0$, or on a simulator error. The
only reward is terminal, $R=\max(e_T/100,0)\in[0,1]$, so a conversation
that does not change the initial state receives $0.30$.
The textual analyses provide privileged feedback about the trajectory.

We translate the released data and environment prompts into English, yielding
500 training personas with 16 openers each (8,000 rows) and 100 disjoint
validation personas. GPT-5.6-sol independently translated each item, compared
the Chinese and English versions side by side, checked semantic fidelity, and
autonomously revised discrepancies. Mechanical checks preserved parser-critical
labels, and a bilingual human speaker verified the final environment prompt.

All runs use the same frozen Qwen3.8-27B-FP8 user simulator and judge with low
reasoning effort, temperature 0.5, and a fixed prompt. Qwen3 policies use native
thinking mode, but private reasoning is removed before the simulator sees a
reply. During initial reproductions of the Chinese baselines, policies began
heavily exploiting the simulator after roughly 200 updates by leaking
reasoning, emitting reply scaffolding, or fabricating the next user turn. A
deterministic reply guard now strips these channels before judging, logs each
intervention, and is identical in training and evaluation.

\paragraph{GRPO and failure-routed SDPO objectives.} Each step samples 32 prompts and $G=4$ independent conversations per prompt.
Both arms use the clipped, token-normalized GRPO surrogate with
$\epsilon=0.2$, no reference KL, and no entropy bonus
\citep{shao2024deepseekmath}; Appendix~\ref{sec:objective-details} gives the
full objective. Each rollout is one on-policy update, and all policy tokens,
including private reasoning, are trained.

Following SRPO \citep{li2026srpo}, the hybrid arm adds the SDPO teacher only
for failures with $R_i<0.75$ and a usable English critique; successful and
filtered trajectories receive only the GRPO loss. Let $x_i$ denote the
dialog context and $f_i$ the simulator's terminal emotion analysis,
appended to the dialog as privileged feedback. The student and its
feedback-conditioned self-teacher are the \emph{same} current policy under
two contexts,
\begin{equation}
  p_{i,t}=\pi_\theta\!\left(\cdot\mid x_i,\,y_{i,<t}\right),
  \qquad
  q_{i,t}=\operatorname{sg}\!\left[\pi_\theta\!\left(\cdot\mid x_i\oplus
  f_i,\,y_{i,<t}\right)\right],
  \label{eq:teacher}
\end{equation}
where $\oplus$ denotes appending the critique to the context and
$\operatorname{sg}[\cdot]$ stops gradients through the teacher. We condition the teacher only on trajectory critiques, without successful sibling solutions \citep{huebotter2026sdpo}. The
teacher is evaluated on the student's final reply; it does not generate a new
response. With $M=\bigcup_i M_i^L$ the set of selected tokens across routed
failures, the hybrid objective is
\begin{equation}
  \mathcal L_{\mathrm{hybrid}}=
  0.5\,\mathcal L_{\mathrm{GRPO}}+
  \frac{0.5}{|M|}\!\sum_{i:R_i<.75}\sum_{t\in M_i^L}
  D_{\mathrm{JS}}\!\left(p_{i,t}\,\|\,q_{i,t}\right),
  \label{eq:hybrid}
\end{equation}
where $M_i^L$ selects non-thinking tokens from the last assistant turn and
$D_{\mathrm{JS}}$ is the Jensen--Shannon divergence. Both distributions are
renormalized over the teacher's top 20 tokens before computing
Eq.~\eqref{eq:hybrid}. The prompt, routing, divergence, masking, and loss
weights are frozen across scales; we omit SRPO's entropy-aware weighting of
distillation targets \citep{li2026srpo}.

\paragraph{Scaling grid and analysis.} We fully fine-tune each model for 100 steps and validate every five steps on
the same 100 held-out profiles. Apart from model-specific parallelism, the
eight runs share data order, sampling, optimizer, simulator, guard, and seed
(42). The 30B-A3B model activates about 3B parameters per token and its router
is frozen, providing a contrast between active and total capacity.

Before training, we test the self-teaching premise offline. For 415 failures
from an earlier 8B policy, each candidate writes the final reply with and
without its critique; the frozen simulator scores both. Critique gain rises
monotonically and changes sign between 8B and 14B (Appendix
Table~\ref{tab:grid}). Time-series standard errors and $t$ tests adjust effective sample size for
lag-one autocorrelation. Checkpoint sign tests are descriptive because
checkpoints are dependent; none of these tests estimates across-seed
uncertainty. Absolute rewards are not compared across tiers.

\section{Results}

\begin{figure}[t]
  \centering
  \includegraphics[width=0.80\linewidth]{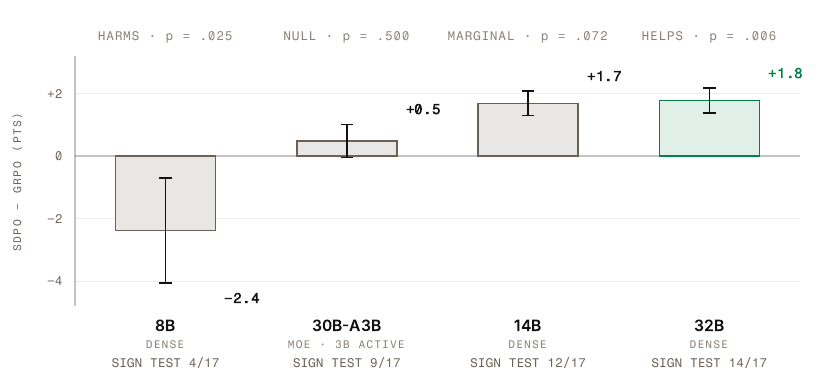}
  \caption{Mean SDPO-minus-GRPO validation-accuracy gap over steps 20--100.
  Error bars: $\pm1$ s.e., adjusted for lag-one autocorrelation. Labels report
  within-seed checkpoint sign tests, not across-run uncertainty.}
  \label{fig:grid-results}
\end{figure}

All eight arms completed 100 updates. The effect of self-distillation varies across model tiers
(Figure~\ref{fig:grid-results}). Over steps 20--100, the mean SDPO-minus-GRPO
gap is $-2.4$ points at 8B, $+0.5$ for 30B-A3B, $+1.7$ at 14B, and $+1.8$ at
32B. The 32B pair separates under the reported within-run tests
(14/17 positive gaps; one-sided sign $p=.006$). The 14B series is positive
under an empirical, autocorrelation-corrected $t$ test but marginal by the sign
test ($12/17$, $p=.072$); 30B-A3B is null under all tests. At 8B, only 4/17
gaps are positive (one-sided negative sign $p=.025$), and the final gap is
$-0.121$, about 3.9 times the estimated noise standard deviation of a single
gap.

Prior SDPO work finds that Qwen3-8B self-teaches on reasoning, tool use, and
programming, with gains increasing with scale \citep{huebotter2026sdpo}. Its
failure here suggests a task-dependent capability floor that is higher for
conversational alignment under our critique-only \textsc{RLVER-EN} setup than
for those verifiable domains.

Where the self-teaching premise holds, SDPO also learns faster. At 32B it
reaches validation accuracy 0.70 in 50 steps versus 75 for GRPO (33\% fewer),
and its best checkpoint is 0.750 versus 0.730. The final points converge
(0.714 versus 0.718), so the supported claim is faster learning and a higher
peak, not a persistent endpoint gap. At 8B, SDPO peaks at 0.587 and then falls
to 0.533 while GRPO rises to 0.654. Best-checkpoint gaps
increase as $-0.067,-0.001,+0.005,+0.020$ for 8B, 14B, 30B-A3B, and 32B,
exactly matching the pre-run critique-screen ranking. This agreement concerns best-checkpoint gains; the mean-gap ordering of
14B and 30B-A3B differs. Full learning curves and
checkpoint-wise gap series appear in Appendix Figures~\ref{fig:learning-curves}
and~\ref{fig:gap-series}.

\section{Discussion}

Rich feedback is not automatically instructive. At 8B, learning from the
critique hurts; at 32B, the same intervention speeds learning and improves the
best checkpoint. The 30B-A3B null suggests that nominal size alone does not
determine whether a model can teach itself from critique. Its limited active
capacity or frozen router may matter, but we do not identify the cause.

These results illustrate a challenge in bidirectional alignment:
teaching changes the model, the model changes the simulated user's state,
and that evolving state changes both the target of assistance and the
feedback available for learning. This motivates studying feedback that
explains how a reply changed the interaction, beyond a final conversation
score. Our results suggest an important condition: the learner must be
capable of interpreting that feedback.

Our evidence remains narrow. The grid uses one seed and one policy family;
checkpoint measurements are correlated, best-checkpoint scores are noisy
maxima, and longer-horizon gains are unknown. The 32B mean gain is modest
($+1.8$ points), with no final-checkpoint advantage. Training and evaluation
rely on a fixed, same-family simulator in a machine-translated environment,
so shared model biases may affect the results. We conduct no human
evaluation or real-user interaction study. We have not shown that the
simulator's state transitions match human responses, nor that higher reward
reflects human preferences or benefits real users.

Future work should validate simulators against human interactions and
judgments, drawing on measures of simulator fidelity such as the User-Sim
Index \citep{zhou2026sim2real}, and repeat training across independent seeds,
model families, and multi-turn benchmarks. Comparisons with DITTO, which
uses verbal feedback to generate improved rollouts and jointly optimizes
original and revised rollouts with GRPO \citep{sun2026ditto}, would help test
whether the observed capability floor is specific to self-distillation.
Turn-level critiques and longer interactions would also test whether
rich-feedback learning remains stable as the interaction evolves.

\clearpage

\begin{ack}
We thank Inflection AI and our CTO, Dr. Vibhu Mittal, for their support and
guidance.

We used AI coding agents, including Claude Code and Codex powered by
Anthropic and OpenAI models, for code development, implementation,
testing, data analysis, and writing assistance. All claims were verified
by the human authors, who take full responsibility for the accuracy,
integrity, and content of this work.
\end{ack}

\bibliographystyle{plainnat}
\bibliography{ref}

@article{wang2025rlver,
  title   = {{RLVER}: Reinforcement Learning with Verifiable Emotion Rewards for Empathetic Agents},
  author  = {Wang, Peisong and Ma, Ruotian and Zhang, Bang and Chen, Xingyu and He, Zhiwei and Luo, Kang and Lv, Qingsong and Jiang, Qingxuan and Xie, Zheng and Wang, Shanyi and Li, Yuan and Ye, Fanghua and Li, Jian and Yang, Yifan and Tu, Zhaopeng and Li, Xiaolong},
  journal = {arXiv preprint arXiv:2507.03112},
  year    = {2025}
}

@article{huebotter2026sdpo,
  title   = {Reinforcement Learning via Self-Distillation},
  author  = {H{\"u}botter, Jonas and L{\"u}beck, Frederike and Behric, Lejs and Baumann, Anton and Bagatella, Marco and Marta, Daniel and Hakimi, Ido and Shenfeld, Idan and Kleine Buening, Thomas and Guestrin, Carlos and Krause, Andreas},
  journal = {arXiv preprint arXiv:2601.20802},
  year    = {2026}
}

@article{ye2026rapo,
  title   = {Listening to the Echo: User-Reaction Aware Policy Optimization via Scalar-Verbal Hybrid Reinforcement Learning},
  author  = {Ye, Jing and Zhao, Xinpei and Xiang, Lu and Zhang, Yaping and Zong, Chengqing},
  journal = {arXiv preprint arXiv:2603.15434},
  year    = {2026}
}

@article{li2026srpo,
  title   = {Unifying Group-Relative and Self-Distillation Policy Optimization via Sample Routing},
  author  = {Li, Gengsheng and Yang, Tianyu and Fang, Junfeng and Song, Mingyang and Zheng, Mao and Guo, Haiyun and Zhang, Dan and Wang, Jinqiao and Chua, Tat-Seng},
  journal = {arXiv preprint arXiv:2604.02288},
  year    = {2026}
}

@article{zhang2025sage,
  title   = {Sentient Agent as a Judge: Evaluating Higher-Order Social Cognition in Large Language Models},
  author  = {Zhang, Bang and Ma, Ruotian and Jiang, Qingxuan and Wang, Peisong and Chen, Jiaqi and Xie, Zheng and Chen, Xingyu and Wang, Yue and Ye, Fanghua and Li, Jian and Yang, Yifan and Tu, Zhaopeng and Li, Xiaolong},
  journal = {arXiv preprint arXiv:2505.02847},
  year    = {2025}
}

@article{shao2024deepseekmath,
  title   = {{DeepSeekMath}: Pushing the Limits of Mathematical Reasoning in Open Language Models},
  author  = {Shao, Zhihong and Wang, Peiyi and Zhu, Qihao and Xu, Runxin and Song, Junxiao and Bi, Xiao and Zhang, Haowei and Zhang, Mingchuan and Li, Y. K. and Wu, Y. and Guo, Daya},
  journal = {arXiv preprint arXiv:2402.03300},
  year    = {2024}
}

@article{shen2024bidirectional,
  title   = {Position: Towards Bidirectional Human-{AI} Alignment},
  author  = {Shen, Hua and Knearem, Tiffany and Ghosh, Reshmi and Alkiek, Kenan and Krishna, Kundan and Liu, Yachuan and Ma, Ziqiao and Petridis, Savvas and Peng, Yi-Hao and Qiwei, Li and Rakshit, Sushrita and Si, Chenglei and Xie, Yutong and Bigham, Jeffrey P. and Bentley, Frank and Chai, Joyce and Lipton, Zachary and Mei, Qiaozhu and Mihalcea, Rada and Terry, Michael and Yang, Diyi and Morris, Meredith Ringel and Resnick, Paul and Jurgens, David},
  journal = {arXiv preprint arXiv:2406.09264},
  year    = {2025}
}

@article{sharma2023sycophancy,
  title   = {Towards Understanding Sycophancy in Language Models},
  author  = {Sharma, Mrinank and Tong, Meg and Korbak, Tomasz and Duvenaud, David and Askell, Amanda and Bowman, Samuel R. and Cheng, Newton and Durmus, Esin and Hatfield-Dodds, Zac and Johnston, Scott R. and Kravec, Shauna and Maxwell, Timothy and McCandlish, Sam and Ndousse, Kamal and Rausch, Oliver and Schiefer, Nicholas and Yan, Da and Zhang, Miranda and Perez, Ethan},
  journal = {arXiv preprint arXiv:2310.13548},
  year    = {2023}
}

@article{williams2024manipulation,
  title   = {On Targeted Manipulation and Deception when Optimizing {LLMs} for User Feedback},
  author  = {Williams, Marcus and Carroll, Micah and Narang, Adhyyan and Weisser, Constantin and Murphy, Brendan and Dragan, Anca},
  journal = {arXiv preprint arXiv:2411.02306},
  year    = {2024}
}

@article{casper2023rlhf,
  title   = {Open Problems and Fundamental Limitations of Reinforcement Learning from Human Feedback},
  author  = {Casper, Stephen and Davies, Xander and Shi, Claudia and Gilbert, Thomas Krendl and Scheurer, J{\'e}r{\'e}my and Rando, Javier and Freedman, Rachel and Korbak, Tomasz and Lindner, David and Freire, Pedro and Wang, Tony and Marks, Samuel and Segerie, Charbel-Rapha{\"e}l and Carroll, Micah and Peng, Andi and Christoffersen, Phillip and Damani, Mehul and Slocum, Stewart and Anwar, Usman and Siththaranjan, Anand and Nadeau, Max and Michaud, Eric J. and Pfau, Jacob and Krasheninnikov, Dmitrii and Chen, Xin and Langosco, Lauro and Hase, Peter and B{\i}y{\i}k, Erdem and Dragan, Anca and Krueger, David and Sadigh, Dorsa and Hadfield-Menell, Dylan},
  journal = {arXiv preprint arXiv:2307.15217},
  year    = {2023}
}

@article{kong2025segmentsdpo,
  title   = {{SDPO}: Segment-Level Direct Preference Optimization for Social Agents},
  author  = {Kong, Aobo and Ma, Wentao and Zhao, Shiwan and Li, Yongbin and Wu, Yuchuan and Wang, Ke and Liu, Xiaoqian and Li, Qicheng and Qin, Yong and Huang, Fei},
  journal = {arXiv preprint arXiv:2501.01821},
  year    = {2025}
}

@article{liu2021esconv,
  title   = {Towards Emotional Support Dialog Systems},
  author  = {Liu, Siyang and Zheng, Chujie and Demasi, Orianna and Sabour, Sahand and Li, Yu and Yu, Zhou and Jiang, Yong and Huang, Minlie},
  journal = {arXiv preprint arXiv:2106.01144},
  year    = {2021}
}

@article{zheng2022augesc,
  title   = {{AugESC}: Dialogue Augmentation with Large Language Models for Emotional Support Conversation},
  author  = {Zheng, Chujie and Sabour, Sahand and Wen, Jiaxin and Zhang, Zheng and Huang, Minlie},
  journal = {arXiv preprint arXiv:2202.13047},
  year    = {2022}
}

@article{zhou2026sim2real,
  title   = {Mind the {Sim2Real} Gap in User Simulation for Agentic Tasks},
  author  = {Zhou, Xuhui and Sun, Weiwei and Ma, Qianou and Xie, Yiqing and Liu, Jiarui and Du, Weihua and Welleck, Sean and Yang, Yiming and Neubig, Graham and Wu, Tongshuang and Sap, Maarten},
  journal = {arXiv preprint arXiv:2603.11245},
  year    = {2026},
  url     = {https://arxiv.org/abs/2603.11245}
}

@article{sun2026ditto,
  title   = {Reinforcing Human Behavior Simulation via Verbal Feedback},
  author  = {Sun, Weiwei and Zhou, Xuhui and Liu, Jiarui and Du, Weihua and Sun, Haojia and Xie, Yiqing and Ma, Qianou and Chen, Sihao and Wan, Mengting and Yang, Longqi and Zhou, Pei and Wu, Sherry and Welleck, Sean and Neubig, Graham and Yang, Yiming and Sap, Maarten},
  journal = {arXiv preprint arXiv:2605.20506},
  year    = {2026},
  url     = {https://arxiv.org/abs/2605.20506}
}

\clearpage
\appendix

\section{Supplementary results}

\begin{table}[H]
  \centering
  \caption{Offline critique screen on 415 paired failures. Gain is emotion
  points (mean $\pm$ s.e.).}
  \label{tab:grid}
  \begin{tabular}{lrr}
    \toprule
    Model & Gain & Win rate \\
    \midrule
    Qwen3-8B & $-2.21\pm.29$ & .34 \\
    Qwen3-14B & $+1.40\pm.20$ & .64 \\
    Qwen3-30B-A3B & $+1.94\pm.23$ & .66 \\
    Qwen3-32B & $+2.13\pm.20$ & .69 \\
    \bottomrule
  \end{tabular}
\end{table}

\begin{figure}[H]
  \centering
  \includegraphics[width=\linewidth]{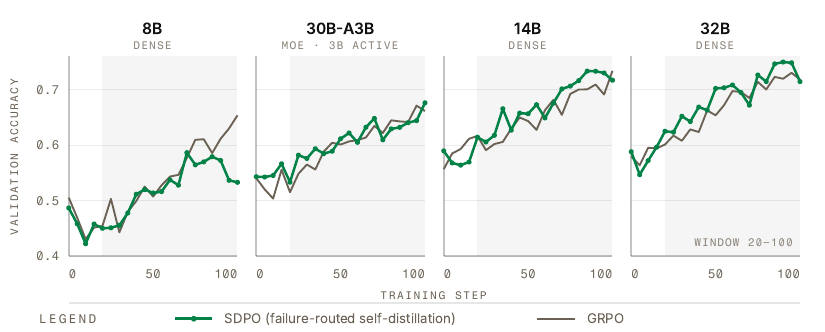}
  \caption{Validation accuracy for GRPO (brown) and failure-routed SDPO
  (green, with markers) across model tiers and training steps. The shaded
  region marks the steps 20--100 analysis window. SDPO degrades at 8B, tracks GRPO at 30B-A3B, and improves learning
  most clearly at 14B and 32B.}
  \label{fig:learning-curves}
\end{figure}

\begin{figure}[H]
  \centering
  \includegraphics[width=\linewidth]{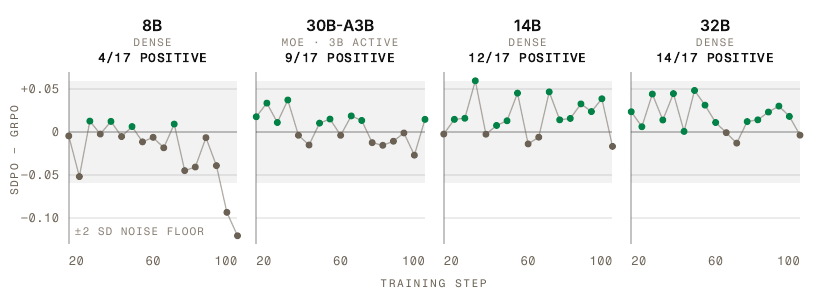}
  \caption{Checkpoint-wise validation-accuracy gaps (SDPO minus GRPO) over
  steps 20--100; positive gaps are green. The shaded band shows a $\pm 2$ standard-deviation estimate of
  the single-checkpoint noise floor. Positive checkpoints become more frequent
  with policy capability, from 4/17 at 8B to 14/17 at 32B.}
  \label{fig:gap-series}
\end{figure}

\clearpage
\section{Objective details}
\label{sec:objective-details}

For a group of trajectories $\{y_i\}_{i=1}^{G}$ with terminal rewards $R_i$,
GRPO assigns each trajectory the group-normalized advantage
\begin{equation}
  A_i=\frac{R_i-\operatorname{mean}(\{R_j\}_{j=1}^{G})}
           {\operatorname{std}(\{R_j\}_{j=1}^{G})},
\end{equation}
broadcast to all of its tokens, and both arms use the clipped,
token-normalized surrogate
\begin{equation}
  \begin{aligned}
  \mathcal L_{\mathrm{GRPO}}
  &=-\frac{1}{\sum_i |y_i|}\sum_{i}\sum_{t}
  \min\!\Big(\rho_{i,t}A_i,\;
  \operatorname{clip}(\rho_{i,t},1-\epsilon,1+\epsilon)\,A_i\Big),\\
  \rho_{i,t}
  &=\frac{\pi_\theta(y_{i,t}\mid x_i,y_{i,<t})}
           {\pi_{\theta_{\mathrm{old}}}(y_{i,t}\mid x_i,y_{i,<t})}.
  \end{aligned}
  \label{eq:grpo}
\end{equation}
with $\epsilon=0.2$, no reference KL, and no entropy bonus
\citep{shao2024deepseekmath}. Each rollout is one on-policy update, and all
policy tokens, including private reasoning, are trained.

\end{document}